\documentclass[letterpaper]{article}
\usepackage{aaai2027}
\usepackage[hyphens]{url}
\usepackage{graphicx}
\usepackage{amsmath,amssymb,amsthm}
\usepackage{booktabs}
\usepackage{natbib}
\usepackage{caption}
\usepackage{siunitx}
\DeclareSIUnit{\percentagepoint}{\text{percentage points}}
\usepackage[noend, ruled, vlined]{algorithm2e}
\usepackage[countmax]{subfloat}
\usepackage{multirow}
\usepackage{tikz}
\usetikzlibrary{arrows.meta}

\SetKwInput{Input}{Input}
\SetKwInput{Output}{Output}
\newtheorem{theorem}{Theorem}
\newtheorem{proposition}[theorem]{Proposition}

\title{How Can We Refine Corrupted Graphs without Erasing Anomalies? Intervention-Guided Co-Refinement under Joint Corruption}
\author{
    Xudong Liu\textsuperscript{\rm 1}\equalcontrib,
    Zhao Qin\textsuperscript{\rm 1}\equalcontrib,
    Shenghe Zheng\textsuperscript{\rm 2},
    Yiding Fu\textsuperscript{\rm 1},
    Zhaonian Zou\textsuperscript{\rm 1}\corresponding
}
\affiliations{
    \textsuperscript{\rm 1}School of Computer Science and Technology, Harbin Institute of Technology, Harbin, China\\
    \textsuperscript{\rm 2}Department of Computer Science and Engineering, The Hong Kong University of Science and Technology, Hong Kong, China\\
    \{xdliu, zhaoqin\}@stu.hit.edu.cn,
    shenghez.zheng@gmail.com,
    23b903060@stu.hit.edu.cn,
    znzou@hit.edu.cn
}

\begin{document}

\maketitle

\begin{abstract}
Graph anomaly detection often relies on discrepancies between nodes and their neighborhoods. When graph structure and node features are both corrupted, joint denoising can reinforce unreliable agreement between the two views and smooth away residuals that reveal anomalies. We propose \textsc{EchoSafe}, a dual-channel framework that refines representations for anomaly detection by separating neighborhood consensus from protected residuals. In each round, \textsc{EchoSafe} tests the evidence for refinement by temporarily removing low-credibility edges and masking the representation dimensions with the largest deviations from the neighborhood consensus. An anti-echo gate prevents fragile agreement from increasing edge credibility, and a residual selector retains node-specific deviations that persist under the interventions. Edge credibility is maintained across rounds, while feature credibility is recomputed in each round. Across six benchmarks, \textsc{EchoSafe} achieves the highest mean AUROC on four under independently generated structure and feature corruption and on five under coupled corruption.
\end{abstract}

\begin{links}
    \link{Code}{https://github.com/lxdgogogo/EchoSafe}
\end{links}

\section{Introduction}

Graph anomaly detection (GAD) aims to identify a small set of anomalous nodes among predominantly normal nodes, with applications in transaction networks, review graphs, and online interaction systems~\cite{dominant:DBLP:conf/sdm/DingLBL19,gadbench:DBLP:conf/nips/TangHGZL23}. Most contemporary GAD models rely on message passing, in which each node aggregates information from its neighbors and the resulting representations are used to compute anomaly scores. When graph topology and node features are reliable, such aggregation can enhance informative signals for anomaly detection. In practical deployments, however, both edges and features may be noisy or adversarially manipulated~\cite{nettack:DBLP:conf/kdd/ZugnerAG18,gnnguard:DBLP:conf/nips/ZhangZ20a}. Under joint corruption, a discrepancy between a node and its neighborhood may reflect a genuine anomaly or arise from corrupted inputs. Message passing can propagate corrupted information and weaken the signals that distinguish anomalous nodes.

\begin{figure*}[t]
    \centering
    \includegraphics[width=\textwidth]{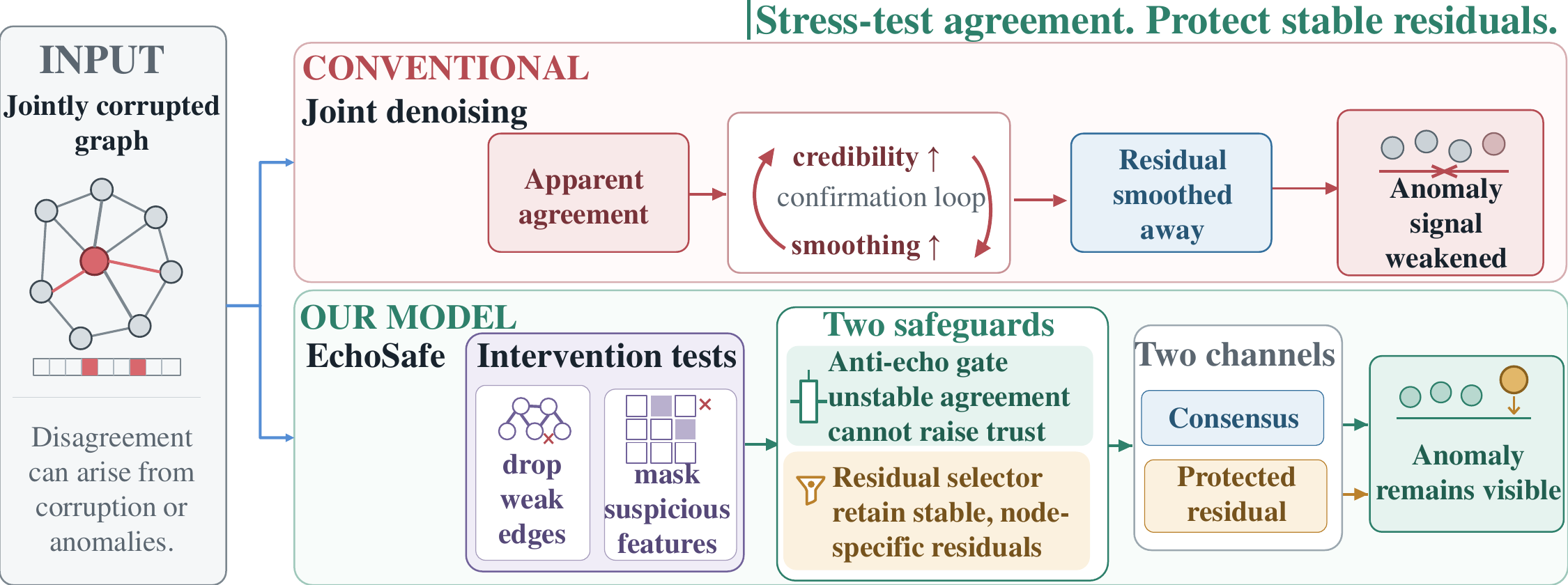}
    \caption{Under joint structure--feature corruption, apparent cross-view agreement can form a confirmation loop that increases the credibility of unreliable evidence while smoothing weakens anomaly-specific residuals. \textsc{EchoSafe} stress-tests agreement through edge and feature interventions, blocks unstable agreement from increasing trust, and preserves intervention-stable, node-specific residual evidence.}
    \label{fig:teaser}
\end{figure*}

Robust graph learning methods seek to mitigate the influence of unreliable graph observations. Structure-learning approaches such as \textsc{Pro-GNN} refine graph topology for downstream inference~\cite{prognn:DBLP:conf/kdd/Jin0LTWT20}, while joint denoising methods such as \textsc{UGD} exploit the mutual dependence between graph structure and node features. When both views are corrupted, this dependence can create a feedback loop. Spurious edges can pull a node's representation toward the unreliable neighbors, and the resulting feature similarity can make those same edges appear more credible. As refinement continues, smoothing can also suppress the high-frequency deviations that help identify anomalous nodes~\cite{oversmooth:DBLP:conf/aaai/LiHW18,oono:DBLP:conf/iclr/OonoS20,bwgnn:DBLP:conf/icml/TangLGL22}. For GAD, therefore, the key question is not only how to remove corruption, but also what information should be preserved during refinement. Figure~\ref{fig:teaser} illustrates this failure mode and motivates two decisions for robust GAD: when to trust apparent agreement and which residuals to preserve.

We use two interventions to assess both agreement and residuals: temporarily removing low-credibility edges and masking the representation dimensions that differ most from the neighborhood consensus. When strong agreement between a node and its neighborhood is sensitive to these interventions, it may reflect an \emph{echo} of joint corruption, in which corrupted structure and features reinforce each other. Such agreement should therefore not be used to increase edge credibility. A residual is worth preserving when its direction remains stable under the same interventions and its magnitude is large relative to those of credible neighbors.

We propose \textsc{EchoSafe}, a dual-channel co-refinement framework that directly refines node representations for anomaly detection rather than reconstructing a clean graph. The consensus channel aggregates neighborhood evidence weighted by edge credibility, while the protected residual channel retains selected node-specific deviations. When the anti-echo gate flags a node, \textsc{EchoSafe} freezes its consensus representation and prevents the credibility of its incident edges from increasing. The residual selector protects deviations that are both persistent under the interventions and specific to the node. Across refinement rounds, edge credibility is maintained as an explicit iterative trust state, whereas feature credibility is recomputed from the current node--neighborhood disagreement. The representations from both channels are then combined to compute anomaly scores.

Our main contributions are as follows:
\begin{itemize}
\item We identify a failure mode in joint graph denoising in which corrupted structure and features can reinforce spurious agreement while smoothing weakens anomaly evidence. To probe this failure mode, we design a coupled-corruption protocol that aligns injected edges with corrupted node features.

\item We propose \textsc{EchoSafe}, a dual-channel framework that directly refines node representations for anomaly detection. An anti-echo gate limits consensus and edge-credibility updates when apparent agreement is sensitive to intervention, while a residual selector preserves stable, node-specific deviations.

\item We evaluate \textsc{EchoSafe} on six benchmarks under both independent structure--feature corruption and coupled corruption. \textsc{EchoSafe} achieves the highest mean AUROC on four datasets under independent corruption and five under coupled corruption.
\end{itemize}

\section{Related Work}

\noindent\textbf{Robust graph learning.} Robust graph learning studies how to improve graph models under noisy, incomplete, or adversarial graph observations. Graph attacks show that limited structural or feature perturbations can sharply change GNN predictions~\cite{nettack:DBLP:conf/kdd/ZugnerAG18}. A major defense paradigm is robust graph structure learning: \textsc{GNNGuard}~\cite{gnnguard:DBLP:conf/nips/ZhangZ20a} downweights and prunes suspicious edges, while \textsc{Pro-GNN}~\cite{prognn:DBLP:conf/kdd/Jin0LTWT20} learns a cleaner adjacency through sparsity, low-rankness, and feature smoothness regularization. \textsc{IDGL}~\cite{idgl:DBLP:conf/nips/ChenWZ20}, \textsc{SLAPS}~\cite{slaps:DBLP:conf/nips/FatemiAK21}, \textsc{CoGSL}~\cite{cogsl:DBLP:conf/www/LiuWWC0S22}, and \textsc{JDR}~\cite{jdr:DBLP:conf/iclr/LinkerhagnerSD25} infer the task-supporting graphs from embeddings, self-supervision, and graph-feature alignment. These methods aim for better prediction on a denoised graph. \textsc{EchoSafe} instead directly refines node representations for anomaly detection: it reweights observed edges but neither reconstructs missing edges nor outputs a repaired feature matrix.

\noindent\textbf{Joint structure--feature denoising.} Joint structure--feature denoising addresses corruption in both graph topology and node features, as errors in one view can reinforce errors in the other. \textsc{UGD}~\cite{ugd:DBLP:conf/cikm/YangM00WLT24} addresses the mutual dependence between structure and feature denoising, while \textsc{JDR}~\cite{jdr:DBLP:conf/iclr/LinkerhagnerSD25} jointly rewires the graph and denoises node features. \textsc{EchoSafe} addresses the same dependency but with a different objective. Rather than reconstructing a clean graph, it separates neighborhood consensus from residual information, tests the stability of cross-view agreement before updating edge credibility, and protects residuals based on their persistence and specificity.

\noindent\textbf{Graph anomaly detection.} Graph anomaly detection seeks to identify nodes whose features, structural roles, or neighborhood interactions deviate from normal graph patterns. Reconstruction-based detectors such as \textsc{DOMINANT}~\cite{dominant:DBLP:conf/sdm/DingLBL19} and \textsc{AnomalyDAE}~\cite{anomalydae:DBLP:conf/icassp/FanZL20}, contrastive methods such as \textsc{CoLA}~\cite{cola:DBLP:journals/tnn/LiuLPGZK22} and \textsc{SL-GAD}~\cite{slgad:DBLP:journals/tkde/ZhengJLCPC23}, and spectral methods such as \textsc{BWGNN}~\cite{bwgnn:DBLP:conf/icml/TangLGL22} score anomalies by combining feature and neighborhood evidence. Recent benchmarks confirm that model rankings vary substantially across datasets and supervision settings~\cite{gadbench:DBLP:conf/nips/TangHGZL23, lightgad:DBLP:journals/kbs/LiuRYZ26}. \textsc{CARE-GNN}~\cite{caregnn:DBLP:conf/cikm/DouL0DPY20}, \textsc{TAM}~\cite{tam:DBLP:conf/nips/QiaoP23}, and \textsc{CES2-GAD}~\cite{ces2gad:DBLP:journals/corr/abs-2508-14684} are more closely related to our setting because they account for misleading neighbors, low local affinity, or suspicious edges around anomalous nodes. These methods reflect a related observation: deviations from neighborhood smoothness can provide useful evidence for anomaly detection. Our focus is different: we aim to refine node representations under joint structure and feature corruption while preserving the high-frequency deviations that reveal anomalies.

\section{Problem Formulation}

Let $G = \left(V, E, \boldsymbol{X}\right)$ be the observed attributed graph, where $V = \left\{v_1, \dots, v_N\right\}$ is the node set, $E \subseteq V \times V$ is the observed edge set, and $\boldsymbol{X} \in \mathbb{R}^{N \times d}$ is the observed node-feature matrix. Joint corruption can add or delete edges and perturb node features while leaving the node set and ground-truth anomaly labels unchanged. The detector has access to the observed graph but lacks access to clean topology and node features.

We study supervised node-level graph anomaly detection. Each node $v_i$ has a binary label $y_i \in \left\{0, 1\right\}$, where $y_i = 1$ denotes an anomaly. During training, the labeled nodes $\mathcal{V}_L \subseteq V$ are observed. The detector $\phi_\Theta$ assigns each node an anomaly score $\hat{y}_i = \phi_\Theta(v_i; G) \in \left[0, 1\right]$. We train the detector by minimizing binary cross-entropy over the labeled training nodes:
\begin{equation}
\label{eqn:bce-objective}
\mathcal{L}_{\mathrm{BCE}} = -\sum_{v_i \in \mathcal{V}_L} \left[ y_i \log \hat{y}_i + \left(1 - y_i\right) \log\left(1 - \hat{y}_i\right) \right].
\end{equation}
At inference time, nodes are ranked in descending order of $\hat{y}_i$, with larger scores indicating greater anomalousness.

\section{Method}

\subsection{Overview}

\textsc{EchoSafe} refines node representations for graph anomaly detection under joint structure and feature corruption. Neighborhood information can improve node representations, but excessive smoothing may remove deviations that are informative for anomaly detection. In GAD, high-frequency components may arise from corruption or contain genuine anomaly signals. \textsc{EchoSafe} therefore separates neighborhood consensus from protected residuals and uses targeted interventions to assess the reliability of both.

Concretely, \textsc{EchoSafe} runs for $T$ refinement rounds indexed by $t = 0, \dots, T - 1$. Let $f_\theta$ be the node encoder, and let $\boldsymbol{h}_i^0 = f_\theta(\boldsymbol{X})_i$ be the initial representation of node $v_i$. \textsc{EchoSafe} keeps two representation states during refinement: the consensus channel $\boldsymbol{c}_i^t$ captures credibility-weighted neighborhood evidence, and the residual channel $\boldsymbol{s}_i^t$ retains node-specific information. We use $\boldsymbol{r}_e^t$ to denote the collection of edge credibilities at round $t$. Edge credibility is maintained and updated across rounds, while feature credibility is recomputed in each round.

\begin{figure*}[t]
    \centering
    \includegraphics[width=\textwidth]{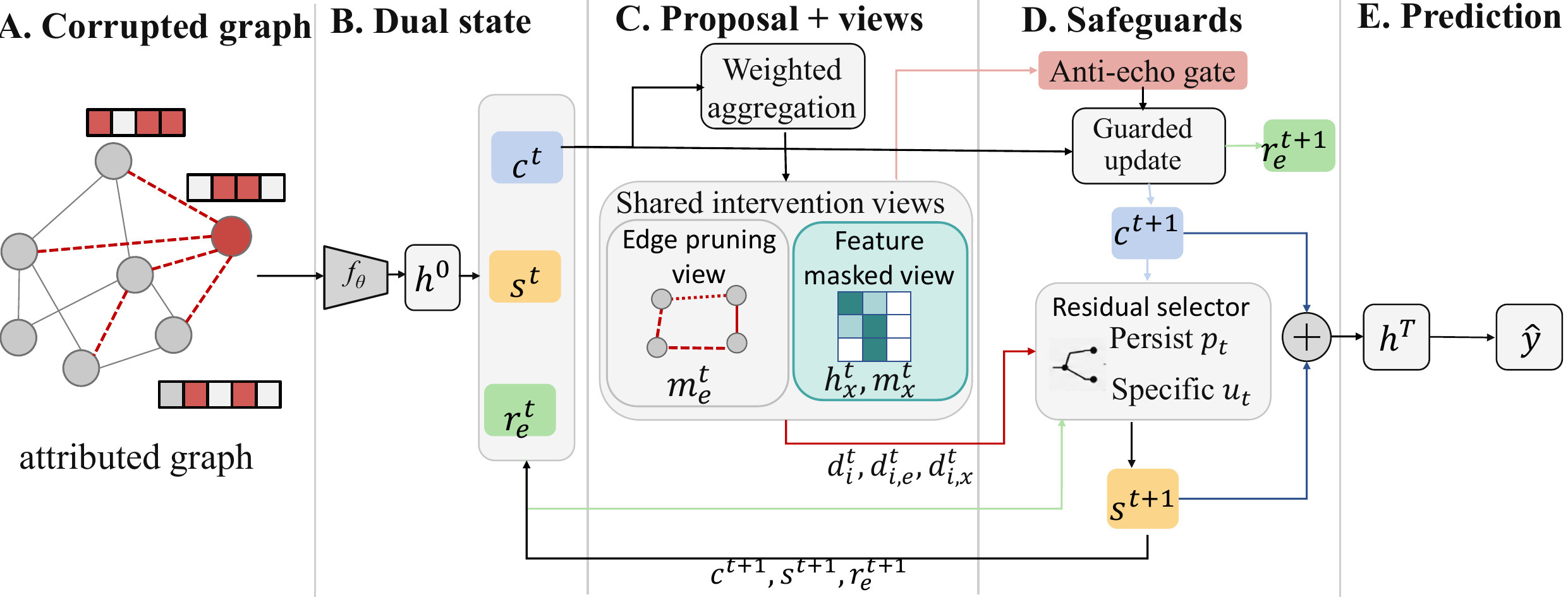}
    \caption{Overview of \textsc{EchoSafe}. At each refinement round, credibility-weighted neighborhood evidence forms the consensus channel, while intervention-stable, node-specific evidence is retained in the protected residual channel. Shared edge-pruning and representation-coordinate-masking interventions drive the anti-echo gate and residual selector; the two channels are then combined for anomaly prediction.}
    \label{fig:framework}
\end{figure*}

In each round, \textsc{EchoSafe} computes a candidate neighborhood consensus and applies two safeguards based on targeted interventions. The anti-echo gate combines node--neighborhood agreement with its sensitivity to the interventions. For flagged nodes, \textsc{EchoSafe} freezes the consensus state and prevents incident edge credibilities from increasing. The residual selector protects deviations whose directions remain stable under the interventions and whose magnitudes are large relative to those of credible neighbors. Both safeguards use the same two interventions: temporarily removing low-credibility edges and masking highly discrepant representation dimensions. After $T$ rounds, the anomaly prediction head scores each node using $\boldsymbol{h}_i^T = \boldsymbol{c}_i^T + \boldsymbol{s}_i^T$. Figure~\ref{fig:framework} summarizes the pipeline.

\subsection{Dual-Channel Co-Refinement}

\textsc{EchoSafe} treats edge credibility and feature credibility differently during refinement. Edge credibility is maintained across rounds because increasing the weight of an unreliable edge can repeatedly propagate corrupted information. In contrast, feature credibility is recomputed from the current node--neighborhood disagreement to avoid reinforcing errors in previous credibility estimates. During refinement, the consensus representation $\boldsymbol{c}_i^t$ is updated using information from credible neighbors, while the residual representation $\boldsymbol{s}_i^t$ preserves selected node-specific deviations.

We initialize $\boldsymbol{c}_i^0 = \boldsymbol{h}_i^0$ and $\boldsymbol{s}_i^0 = \boldsymbol{0}$. Let $\eta_e \in \left(0, 1\right]$ be the edge-credibility update rate. To obtain an initial edge ranking for the first intervention, we initialize edge credibility based on the similarity between the initial node representations, without updating the representations themselves.
\begin{equation*}
q_{ij}^{\mathrm{init}} = \sigma\!\left(2\cos(\boldsymbol{h}_i^0, \boldsymbol{h}_j^0)\right),
\qquad
r_{ij}^{e, 0} = \left(1 - \eta_e\right) + \eta_e q_{ij}^{\mathrm{init}}.
\end{equation*}
This initialization can only decrease edge credibility from its initial value of one. The guarded refinement begins after this step. Exact ties are resolved by a fixed edge order. Here $r_{ij}^{e, t} \in \left[0, 1\right]$ denotes edge reliability at round $t$. Let $\mathcal{N}_i$ denote the observed neighbor set of $v_i$. For each node $v_i$, we compute its neighborhood consensus proposal $\boldsymbol{m}_i^t$ and current feature credibility $r_i^{x, t}$ as follows:
\begin{equation}
\label{eqn:message}
\begin{aligned}
    \boldsymbol{m}_i^t &= \sum_{j \in \mathcal{N}_i} \frac{r_{ij}^{e, t}}{\sum_{k \in \mathcal{N}_i} r_{ik}^{e, t}} \boldsymbol{c}_j^t,\\
    r_i^{x, t} &= \exp\!\left(-\frac{\left\lVert \boldsymbol{h}_i^0 - \boldsymbol{m}_i^t \right\rVert}{\left\lVert \boldsymbol{h}_i^0 \right\rVert}\right).
\end{aligned}
\end{equation}
For each observed edge $\left(v_i, v_j\right)$, we compute the compatibility score
\begin{equation}
\label{eqn:edge-score}
    q_{ij}^t = \sigma\!\left(2\cos(\boldsymbol{c}_i^t, \boldsymbol{c}_j^t) - \nu_i^t - \nu_j^t\right),
\end{equation}
where $\sigma(\cdot)$ is the logistic sigmoid function, and $\nu_i^t = \left\lVert \boldsymbol{s}_i^t \right\rVert / \left\lVert \boldsymbol{c}_i^t \right\rVert$ is the residual-to-consensus magnitude ratio. The residual penalty prevents consensus similarity alone from assigning a high compatibility score to an edge when either endpoint has a large residual relative to its consensus representation. The anti-echo gate is applied later as a safety constraint rather than folded into this score. The node update uses $\omega_i^t = \left(\frac{1}{\left\lvert \mathcal{N}_i \right\rvert} \sum_{j \in \mathcal{N}_i} r_{ij}^{e, t}\right) r_i^{x, t}$, where $\omega_i^t$ is the consensus update weight for node $v_i$. The guarded updates of $\boldsymbol{r}_e^{t + 1}$ and $\boldsymbol{c}^{t + 1}$ are defined next. The refined representation after each round is $\boldsymbol{h}_i^{t + 1} = \boldsymbol{c}_i^{t + 1} + \boldsymbol{s}_i^{t + 1}$.

\subsection{Intervention-Guided Safeguards}

Joint corruption can make a node appear consistent with unreliable neighbors or introduce deviations that resemble anomaly signals. We therefore introduce two interventions to assess the reliability of agreement and residual evidence: edge pruning and representation-coordinate masking. The anti-echo gate measures how much node--neighborhood agreement changes under these interventions. The residual selector tests whether the direction of node--neighborhood disagreement persists under the same interventions.

We use $e$ and $x$ to denote the views produced by edge pruning and representation-coordinate masking, respectively. For each node $v_i$, we remove a fixed fraction of its incident edges with the lowest credibility, and denote the remaining neighbors by $\mathcal{N}_{i, e}^t$. For representation-coordinate masking, we set the entries of $\boldsymbol{b}_i^t$ to one at the fraction $\rho$ of coordinates with the largest absolute differences $\left\lvert \boldsymbol{h}_i^0 - \boldsymbol{m}_i^t \right\rvert$ and to zero elsewhere. We apply this mask to both the initial encoding $\boldsymbol{h}_i^0$ and the original consensus proposal $\boldsymbol{m}_i^t$. The resulting views are
\begin{equation}
\label{eqn:intervention-views}
\begin{aligned}
\boldsymbol{m}_{i, e}^t &= \sum_{j \in \mathcal{N}_{i, e}^t} \frac{r_{ij}^{e, t}}{\sum_{k \in \mathcal{N}_{i, e}^t} r_{ik}^{e, t}} \boldsymbol{c}_j^t,\\
\boldsymbol{h}_{i, x}^t &= \boldsymbol{h}_i^0 \odot \left(1 - \boldsymbol{b}_i^t\right),\\
\boldsymbol{m}_{i, x}^t &= \boldsymbol{m}_i^t \odot \left(1 - \boldsymbol{b}_i^t\right),
\end{aligned}
\end{equation}
where $\odot$ denotes elementwise multiplication.

\noindent\textbf{Anti-echo gate.} Under joint corruption, a node can appear to agree with an unreliable neighborhood. The anti-echo gate assesses this risk by measuring how much node--neighborhood agreement changes under edge pruning and representation-coordinate masking. We compute agreement in the original view and two intervened views:
\begin{equation}
\label{eqn:surface-agreement}
\begin{aligned}
a_i^t &= \cos(\boldsymbol{h}_i^0, \boldsymbol{m}_i^t),\\
a_{i, e}^t &= \cos(\boldsymbol{h}_i^0, \boldsymbol{m}_{i, e}^t),\\
a_{i, x}^t &= \cos(\boldsymbol{h}_{i, x}^t, \boldsymbol{m}_{i, x}^t).
\end{aligned}
\end{equation}
We measure intervention instability as the mean absolute change from the original agreement across the two intervened views:
\begin{equation}
\label{eqn:intervention-instability}
z_i^t = \frac{1}{2}\left(
\left\lvert a_i^t - a_{i, e}^t \right\rvert + \left\lvert a_i^t - a_{i, x}^t \right\rvert
\right).
\end{equation}
The echo-risk score weights this instability by the positive part of the original agreement:
\begin{equation}
\label{eqn:echo-risk}
\xi_i^t = \left[a_i^t\right]_+ z_i^t,
\end{equation}
where $\left[a\right]_+ = \max(a, 0)$. The score is therefore zero for non-positive original agreement and increases with instability when the original agreement is positive.
\begin{equation}
\label{eqn:echo-gate}
g_i^t = \mathbf{1}\left[\xi_i^t > \alpha_t\right],
\end{equation}
where $\mathbf{1}\left[\cdot\right]$ is the indicator function. Let $k_q = \left\lfloor qN \right\rfloor$ and take $\alpha_t$ as the $\left(k_q + 1\right)$-st largest $\xi_i^t$. The strict inequality in Eq.~\eqref{eqn:echo-gate} excludes ties at the cutoff, so at most $k_q$ nodes are gated. The positive part in Eq.~\eqref{eqn:echo-risk} excludes non-positive agreement from the high-agreement echo gate. We prove in Appendix~\ref{sec:proofs} that this rule has an exact activation boundary and that a node outside the gate by a sufficient margin remains ungated under bounded perturbations.

For a gated node, \textsc{EchoSafe} freezes its consensus state. Otherwise, the consensus state moves toward the neighborhood proposal with weight $\omega_i^t$:
\begin{equation}
\label{eqn:guarded-consensus}
\boldsymbol{c}_i^{t + 1} =
\begin{cases}
\boldsymbol{c}_i^t, & g_i^t = 1,\\
\left(1 - \omega_i^t\right)\boldsymbol{c}_i^t + \omega_i^t \boldsymbol{m}_i^t, & g_i^t = 0.
\end{cases}
\end{equation}
For an edge with at least one gated endpoint, credibility moves toward the compatibility score only when that score is below the current credibility. Edges with two ungated endpoints use the standard interpolation update:
\begin{equation}
\label{eqn:guarded-edge}
r_{ij}^{e, t + 1} =
\begin{cases}
r_{ij}^{e, t} - \eta_e\left[r_{ij}^{e, t} - q_{ij}^t\right]_+, & g_i^t = 1 \lor g_j^t = 1,\\
\left(1 - \eta_e\right)r_{ij}^{e, t} + \eta_e q_{ij}^t, & \text{otherwise}.
\end{cases}
\end{equation}
Thus, an edge's credibility is non-increasing over consecutive rounds in which at least one endpoint is gated in every round. A node that is gated throughout those rounds retains its consensus state. Appendix~\ref{sec:proofs} formalizes these properties as cumulative anti-echo descent.

\noindent\textbf{Residual selector.} Retaining all residuals may preserve corrupted information, whereas removing them entirely may discard genuine anomaly signals. \textsc{EchoSafe} therefore selects residuals based on two criteria: persistence, which measures the stability of their directions under interventions, and specificity, which measures their magnitudes relative to the residuals of credible neighbors. We compute disagreement in the original and intervened views as
\begin{equation}
\label{eqn:residual-candidate}
\begin{aligned}
\boldsymbol{d}_i^t &= \boldsymbol{h}_i^0 - \boldsymbol{m}_i^t,\\
\boldsymbol{d}_{i, e}^t &= \boldsymbol{h}_i^0 - \boldsymbol{m}_{i, e}^t,\\
\boldsymbol{d}_{i, x}^t &= \boldsymbol{h}_{i, x}^t - \boldsymbol{m}_{i, x}^t.
\end{aligned}
\end{equation}
The persistence score averages the cosine similarities between the original disagreement and the disagreement in each intervened view:
\begin{equation}
\label{eqn:residual-persistence}
p_i^t = \frac{1}{2} \left[ \cos(\boldsymbol{d}_i^t, \boldsymbol{d}_{i, e}^t) + \cos(\boldsymbol{d}_i^t, \boldsymbol{d}_{i, x}^t) \right].
\end{equation}
To assess specificity, we compare the magnitude of $\boldsymbol{d}_i^t$ with the median disagreement magnitude among the most credible neighbors. Let $\mathcal{N}_i^+$ contain the $\rho_N$ fraction of neighbors with the highest edge credibility, where $\rho_N \in \left(0, 1\right]$ is the credible-neighbor proportion. The specificity score is
\begin{equation}
\label{eqn:residual-specificity}
u_i^t =
\frac{\left\lVert \boldsymbol{d}_i^t \right\rVert}
{\operatorname{median}_{j \in \mathcal{N}_i^+} \left\lVert \boldsymbol{d}_j^t \right\rVert}.
\end{equation}

At round $t$, we set $\beta_t$ and $\delta_t$ to the $\left(k_q + 1\right)$-st largest persistence and specificity scores, respectively. A node is selected only if both of its scores strictly exceed their respective cutoffs. This excludes ties at either cutoff and limits selection to at most $k_q$ nodes per round. For each selected node, we retain a fraction $\gamma$ of the difference between its initial encoding $\boldsymbol{h}_i^0$ and its updated consensus state $\boldsymbol{c}_i^{t + 1}$:
\begin{equation}
\label{eqn:residual-update}
\begin{aligned}
\pi_i^t
&= \mathbf{1}\left[p_i^t > \beta_t \land u_i^t > \delta_t\right],\\
\boldsymbol{s}_i^{t + 1}
&= \gamma \pi_i^t \left(\boldsymbol{h}_i^0 - \boldsymbol{c}_i^{t + 1}\right),
\qquad \gamma \in \left(0, 1\right).
\end{aligned}
\end{equation}
For a selected node, the refined representation is $\boldsymbol{h}_i^{t + 1} = \left(1 - \gamma\right)\boldsymbol{c}_i^{t + 1} + \gamma \boldsymbol{h}_i^0$. We set $\gamma = 0.5$ for equal weighting. Appendix~\ref{sec:proofs} gives finite-sample bounds on residual-selection errors under persistence and specificity gap conditions, without assuming independence.

\subsection{Learning}

The final representation is scored by $\hat{y}_i = \sigma\!\left(\boldsymbol{w}^\top \boldsymbol{h}_i^T + b\right)$, where $\boldsymbol{w}$ and $b$ are the weight vector and bias of the linear anomaly head. The encoder and anomaly head are optimized with Eq.~\eqref{eqn:bce-objective}. Gradients pass through $\boldsymbol{h}^T$ and the continuous refinement operations to $f_\theta$. Discrete ranks, masks, $g_i^t$, and $\pi_i^t$ are treated as piecewise-constant stop-gradient decisions. Appendix~\ref{sec:algorithm} gives the full co-refinement algorithm and its complexity.

\section{Experiments}

\begin{table*}[t]
\centering
\caption{AUROC under joint structure--feature corruption with \qty{95}{\percent} confidence intervals. Bold and underline mark the best and second-best unrounded means, respectively}
\label{tab:joint-main}
\setlength{\tabcolsep}{3.0pt}
\begin{tabular}{lccccccc}
\toprule
Dataset & \textsc{BWGNN} & \textsc{CARE-GNN} & \textsc{Pro-GNN} & \textsc{UGD} & \textsc{JDR} & \textsc{CES2-GAD} & \textsc{EchoSafe} \\
\midrule
\textit{Reddit} & $0.579 \pm 0.001$ & \underline{0.657 $\pm$ 0.004} & $0.604 \pm 0.075$ & $0.635 \pm 0.007$ & $0.647 \pm 0.011$ & $0.596 \pm 0.010$ & \textbf{0.660 $\pm$ 0.020} \\
\textit{Weibo} & $0.930 \pm 0.009$ & $0.940 \pm 0.013$ & \textbf{0.980 $\pm$ 0.007} & $0.970 \pm 0.002$ & $0.969 \pm 0.006$ & $0.950 \pm 0.020$ & \underline{0.970 $\pm$ 0.004} \\
\textit{Tolokers} & \underline{0.771 $\pm$ 0.002} & $0.758 \pm 0.001$ & $0.713 \pm 0.001$ & $0.717 \pm 0.001$ & $0.727 \pm 0.021$ & $0.768 \pm 0.001$ & \textbf{0.776 $\pm$ 0.002} \\
\textit{Elliptic} & $0.833 \pm 0.071$ & \textbf{0.866 $\pm$ 0.003} & $0.832 \pm 0.007$ & $0.837 \pm 0.003$ & $0.836 \pm 0.005$ & $0.856 \pm 0.004$ & \underline{0.863 $\pm$ 0.007} \\
\textit{Questions} & $0.649 \pm 0.047$ & $0.685 \pm 0.001$ & $0.674 \pm 0.009$ & $0.680 \pm 0.012$ & $0.693 \pm 0.004$ & \underline{0.702 $\pm$ 0.004} & \textbf{0.717 $\pm$ 0.002} \\
\textit{Yelp} & $0.729 \pm 0.038$ & $0.755 \pm 0.002$ & $0.746 \pm 0.001$ & $0.760 \pm 0.002$ & $0.755 \pm 0.001$ & \underline{0.767 $\pm$ 0.001} & \textbf{0.775 $\pm$ 0.002} \\
\bottomrule
\end{tabular}
\end{table*}

\subsection{Experimental Setup}

\noindent\textbf{Datasets and corruption protocol.} We use the standardized \textsc{GADBench} versions~\cite{gadbench:DBLP:conf/nips/TangHGZL23} of \textit{Reddit}~\cite{jodie:DBLP:conf/kdd/KumarZL19}, \textit{Weibo}~\cite{gal:DBLP:conf/cikm/ZhaoDYJWJ20}, \textit{Tolokers} and \textit{Questions}~\cite{heterophily:DBLP:conf/iclr/PlatonovKDBP23}, and \textit{Elliptic}~\cite{elliptic:DBLP:journals/corr/abs-1908-02591}. The \textit{Yelp} graph is derived from YelpNYC, a dataset of \num{359052} New York City restaurant reviews~\cite{yelp:DBLP:conf/kdd/RayanaA15}. For the main comparison, we generate structural and feature corruptions independently. We randomly delete existing non-self-loop edges and add previously absent edges, each at \qty{2.5}{\percent} of the original edge count. We also randomly select \qty{10}{\percent} of the nodes and inject Gaussian noise with per-dimension standard deviation $0.1\sigma_j$, where $\sigma_j$ is the standard deviation of feature dimension $j$. The coupled stress test in Section~\ref{subsec:coupled-corruption} uses the same edge and node corruption budgets and aligns injected edges with the perturbed features. Appendix~\ref{sec:experimental-settings} provides dataset statistics and full corruption generation details.

\noindent\textbf{\textsc{EchoSafe} configuration.} \textsc{EchoSafe} uses a two-layer \textsc{MLP} encoder with hidden size $512$ and $T = 4$ refinement rounds. We set the edge-credibility update rate to $\eta_e = 0.5$, residual-retention strength to $\gamma = 0.5$, shared intervention rate to $\rho = 0.2$, and credible-neighbor proportion to $\rho_N = 0.5$. We use $q = 0.2$ to set the rank-based cutoffs. We use the same configuration across all datasets.

\noindent\textbf{Compared methods and metrics.} We compare \textsc{EchoSafe} with three strong GAD models, \textsc{BWGNN}~\cite{bwgnn:DBLP:conf/icml/TangLGL22}, \textsc{CARE-GNN}~\cite{caregnn:DBLP:conf/cikm/DouL0DPY20}, \textsc{CES2-GAD}~\cite{ces2gad:DBLP:journals/corr/abs-2508-14684}, and three robust or joint graph-denoising methods, \textsc{Pro-GNN}~\cite{prognn:DBLP:conf/kdd/Jin0LTWT20}, \textsc{UGD}~\cite{ugd:DBLP:conf/cikm/YangM00WLT24}, and \textsc{JDR}~\cite{jdr:DBLP:conf/iclr/LinkerhagnerSD25}. We use AUROC as the primary metric and report macro-F1 and PR-AUC in Appendix~\ref{subsec:additional-metrics}.

\noindent\textbf{Evaluation protocol.} We split nodes into training, validation, and test sets in a $4{:}2{:}4$ ratio. For each of ten random seeds, we select the checkpoint with the highest validation AUROC and evaluate it on the test set. All methods use the same corrupted graph for a given dataset and seed. We report the mean test score and the half-width of its \qty{95}{\percent} confidence interval across seeds. We assess statistical significance using two-sided Welch's $t$-tests at $\alpha = 0.05$.

\begin{table*}[t]
\centering
\caption{AUROC under coupled structure--feature corruption}
\label{tab:coupled-corruption}
\setlength{\tabcolsep}{3.0pt}
\begin{tabular}{lccccccc}
\toprule
Dataset & \textsc{BWGNN} & \textsc{CARE-GNN} & \textsc{Pro-GNN} & \textsc{UGD} & \textsc{JDR} & \textsc{CES2-GAD} & \textsc{EchoSafe} \\
\midrule
\textit{Reddit} & $0.649 \pm 0.001$ & \underline{0.658 $\pm$ 0.004} & $0.610 \pm 0.083$ & $0.645 \pm 0.005$ & $0.647 \pm 0.011$ & $0.654 \pm 0.010$ & \textbf{0.664 $\pm$ 0.068} \\
\textit{Weibo} & $0.928 \pm 0.010$ & $0.943 \pm 0.014$ & \textbf{0.986 $\pm$ 0.004} & \underline{0.979 $\pm$ 0.002} & $0.962 \pm 0.008$ & $0.965 \pm 0.008$ & $0.971 \pm 0.004$ \\
\textit{Tolokers} & $0.775 \pm 0.002$ & $0.773 \pm 0.002$ & $0.726 \pm 0.001$ & $0.739 \pm 0.001$ & $0.737 \pm 0.021$ & \underline{0.793 $\pm$ 0.002} & \textbf{0.816 $\pm$ 0.001} \\
\textit{Elliptic} & $0.833 \pm 0.073$ & $0.870 \pm 0.003$ & $0.836 \pm 0.008$ & $0.843 \pm 0.006$ & $0.842 \pm 0.004$ & \underline{0.877 $\pm$ 0.002} & \textbf{0.885 $\pm$ 0.005} \\
\textit{Questions} & $0.674 \pm 0.026$ & $0.685 \pm 0.002$ & $0.675 \pm 0.011$ & $0.679 \pm 0.016$ & $0.692 \pm 0.002$ & \underline{0.702 $\pm$ 0.002} & \textbf{0.716 $\pm$ 0.002} \\
\textit{Yelp} & $0.763 \pm 0.035$ & $0.775 \pm 0.001$ & $0.753 \pm 0.002$ & $0.783 \pm 0.002$ & $0.774 \pm 0.001$ & \underline{0.784 $\pm$ 0.001} & \textbf{0.791 $\pm$ 0.002} \\
\bottomrule
\end{tabular}
\end{table*}

\subsection{Main Results under Joint Corruption}

We first evaluate \textsc{EchoSafe} under independently generated joint structure--feature corruption.

\noindent\textbf{\textsc{EchoSafe} performs best overall.} In Table~\ref{tab:joint-main}, \textsc{EchoSafe} achieves the highest mean AUROC on four of the six datasets and ranks second on the remaining two. Its mean AUROC is $0.794$, compared with $0.777$ for \textsc{CARE-GNN}, the baseline with the highest average AUROC. The gains are statistically significant on \textit{Tolokers}, \textit{Questions}, and \textit{Yelp}, whereas the $0.003$ lead on \textit{Reddit} is not significant.

\noindent\textbf{Largest AUROC gain on \textit{Questions}.} The largest gain is on \textit{Questions} ($+0.015$), where the strongest alternative is an anomaly detector rather than a graph-reconstruction method. This pattern is consistent with the protected residual channel: node-specific evidence remains visible to the anomaly head instead of being absorbed into neighborhood consensus. Section~\ref{subsec:ablation} tests this explanation directly.

\noindent\textbf{Results on \textit{Weibo} and \textit{Elliptic}.} \textsc{EchoSafe} is significantly below \textsc{Pro-GNN} on \textit{Weibo} and slightly below \textsc{CARE-GNN} on \textit{Elliptic}. \textit{Weibo} is also the only dataset where joint-denoising methods dominate the baselines, suggesting that reconstruction-oriented refinement remains advantageous when cross-view evidence is already consistent. Additional results in Appendix~\ref{subsec:additional-metrics} further show that thresholded classification and minority-focused ranking remain dataset dependent, which bounds the scope of the aggregate AUROC gains.

\subsection{Coupled Corruption Stress Test}
\label{subsec:coupled-corruption}

\noindent\textbf{Protocol.} To evaluate detection under deliberately aligned structure--feature corruption, we construct a coupled-corruption protocol in which injected edges are aligned with corrupted node features under the same \qty{5}{\percent} edge and \qty{10}{\percent} feature budgets. Unlike independent edge and feature perturbations, this protocol creates unreliable agreement between node features and local neighborhoods. Appendix~\ref{subsec:coupled-corruption-protocol} provides full generation details.

\textsc{EchoSafe} achieves the highest mean AUROC on five of the six datasets in Table~\ref{tab:coupled-corruption}. Its AUROC averaged across datasets is $0.807$, compared with $0.796$ for \textsc{CES2-GAD}, the baseline with the highest average AUROC. This advantage under deliberately aligned corruption is consistent with the anti-echo design: intervention tests prevent unreliable cross-view agreement from reinforcing corrupted evidence, while the protected residual channel keeps anomaly-specific deviations available for detection.

\subsection{Ablation Study}
\label{subsec:ablation}

We evaluate four variants on all datasets. \textsc{w/o Gate} disables the anti-echo gate, while \textsc{Agreement-Only} makes gating decisions only on agreement, without considering instability under interventions. \textsc{w/o Residual} removes the residual channel, and \textsc{w/o Selector} retains all candidate residuals without testing their persistence or specificity.

\begin{table*}[t]
\centering
\caption{Detection performance of \textsc{EchoSafe} and its variants}
\label{tab:ablation}
\begin{tabular}{lcccccc}
\toprule
Method & \textit{Reddit} & \textit{Weibo} & \textit{Tolokers} & \textit{Elliptic} & \textit{Questions} & \textit{Yelp} \\
\midrule
\textsc{EchoSafe} & \textbf{0.660 $\pm$ 0.020} & \textbf{0.970 $\pm$ 0.004} & \textbf{0.776 $\pm$ 0.002} & \textbf{0.863 $\pm$ 0.007} & \textbf{0.717 $\pm$ 0.002} & \textbf{0.775 $\pm$ 0.002} \\
\textsc{w/o Gate} & $0.640 \pm 0.019$ & $0.944 \pm 0.002$ & $0.736 \pm 0.003$ & $0.851 \pm 0.004$ & $0.658 \pm 0.033$ & \underline{0.716 $\pm$ 0.001} \\
\textsc{Agreement-Only} & $0.646 \pm 0.024$ & $0.941 \pm 0.005$ & $0.738 \pm 0.004$ & $0.840 \pm 0.005$ & $0.662 \pm 0.037$ & $0.716 \pm 0.001$ \\
\textsc{w/o Residual} & $0.645 \pm 0.023$ & \underline{0.945 $\pm$ 0.002} & \underline{0.739 $\pm$ 0.003} & $0.851 \pm 0.006$ & $0.662 \pm 0.029$ & $0.710 \pm 0.001$ \\
\textsc{w/o Selector} & \underline{0.650 $\pm$ 0.023} & $0.925 \pm 0.004$ & $0.728 \pm 0.002$ & \underline{0.862 $\pm$ 0.006} & \underline{0.664 $\pm$ 0.026} & $0.702 \pm 0.001$ \\
\bottomrule
\end{tabular}
\end{table*}

Table~\ref{tab:ablation} shows that the complete model performs best on every dataset, while the variants reduce average AUROC from $0.794$ to at most $0.759$. The performance drops are particularly pronounced on \textit{Yelp}, \textit{Questions}, and \textit{Tolokers}, suggesting that the benefits of the proposed components extend across multiple datasets.

\textsc{w/o Gate} and \textsc{Agreement-Only} achieve similar results and consistently underperform \textsc{EchoSafe}. This suggests that agreement alone is insufficient for reliable gating and that assessing its stability under targeted interventions is beneficial.

Both removing the residual channel and retaining residuals indiscriminately reduce performance. On \textit{Yelp}, removing the selector reduces AUROC by \qty{7.3}{\percentagepoint}. These results support selective residual preservation rather than simply retaining all deviations. However, removing the selector has little effect on \textit{Elliptic}, suggesting that the benefit of residual selection varies across datasets.

\begin{figure*}[t]
    \centering
    \includegraphics[width=\linewidth]{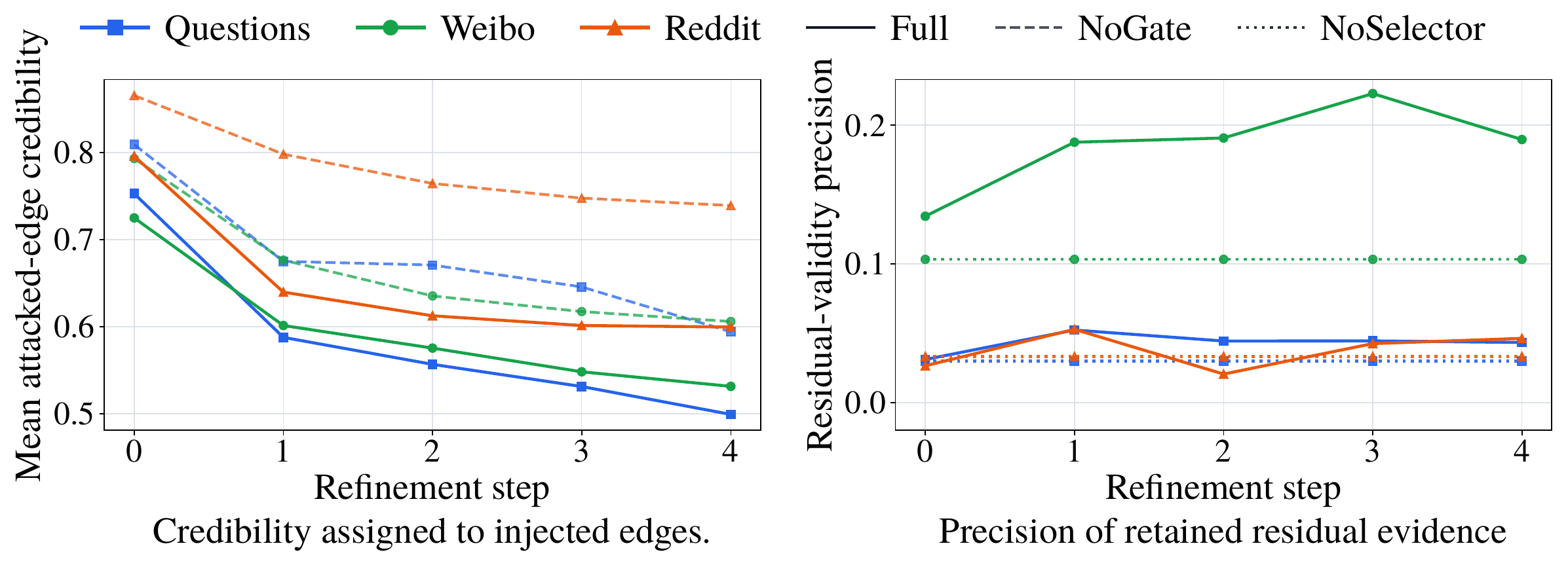}
    \caption{Mechanism diagnostics over refinement. \textsc{Full} denotes \textsc{EchoSafe}. \textsc{NoGate} and \textsc{NoSelector} remove the corresponding safeguard.}
    \label{fig:mechanism-diagnostics}
\end{figure*}

\subsection{Mechanism Diagnostics}

The ablation study demonstrates the effectiveness of the gate and residual selector but does not explain how they improve detection. We therefore examine the behavior of both components across refinement rounds on three datasets. For the gate, we track the mean credibility assigned to injected edges after each refinement step and compare \textsc{Full} with \textsc{NoGate}. This comparison tests whether the gate update reduces the credibility of known corrupted edges, beyond the non-increase guarantee in Eq.~\eqref{eqn:guarded-edge}. For the residual selector, we measure residual-validity precision, defined as the fraction of nodes with retained residuals that are ground-truth anomalies. Step 0 follows the first residual selection.

\noindent\textbf{The gate reduces the credibility of injected edges.} \mbox{Figure~\ref{fig:mechanism-diagnostics}~(left)} shows that \textsc{Full} progressively assigns less credibility to injected edges than \textsc{NoGate} on all three datasets, with a final gap of about $0.14$ on \textit{Reddit}. These results suggest that the gate limits the influence of corrupted edges during refinement, helping explain the performance gains observed in the ablation study.

\noindent\textbf{The selector concentrates residual evidence on anomalous nodes.} \mbox{Figure~\ref{fig:mechanism-diagnostics}~(right)} shows that \textsc{Full} achieves higher residual-validity precision than \textsc{NoSelector} at the final refinement step on all three datasets. On \textit{Weibo}, precision increases from about $0.10$ to $0.19$. \textit{Questions} and \textit{Reddit} fluctuate because valid residuals are sparse. Nevertheless, the overall results show that residual selection concentrates retained evidence on anomalous nodes. Together, these diagnostics support the intended roles of both safeguards.

\noindent\textbf{Robustness to corruption strength.} \textsc{EchoSafe} maintains consistent detection performance as the edge and feature corruption ratios vary from \qty{5}{\percent} to \qty{20}{\percent}. When edge corruption reaches \qty{20}{\percent}, the macro-average AUROC decreases slightly from $0.794$ to $0.788$. Across the feature-corruption sweep, the macro-average AUROC remains between $0.794$ and $0.795$. These results show that \textsc{EchoSafe} is not sensitive to the choice of corruption level within the tested range. Appendix~\ref{subsec:corruption-strength} reports detailed results.

\section{Conclusion}

We presented \textsc{EchoSafe}, a dual-channel co-refinement framework that directly refines node representations for anomaly detection under joint structure and feature corruption. \textsc{EchoSafe} separates neighborhood consensus from protected residuals and uses targeted interventions to assess whether cross-view agreement is reliable and which residuals should be preserved. Across six benchmarks, \textsc{EchoSafe} achieves the highest mean AUROC on four datasets under independently generated corruption and on five under coupled corruption. Mechanism diagnostics show that \textsc{EchoSafe} assigns lower final credibility to injected edges than the variant without the gate. Compared with the variant without the selector, a higher proportion of its retained residuals are associated with anomalous nodes.

\section*{Acknowledgments}

This work was partially supported by the National Natural Science Foundation of China (No. 62072138 and No. 62472123).

\bibliography{references}

\newpage
\appendix

\section{Co-Refinement Algorithm and Complexity}
\label{sec:algorithm}

\subsection{Algorithm}

The complete process of \textsc{EchoSafe} is presented in Algorithm~\ref{alg:echosafe}.

\begin{algorithm}[t]
\caption{\textsc{EchoSafe} co-refinement}
\label{alg:echosafe}
\Input{Graph $G = \left(V, E, \boldsymbol{X}\right)$, refinement rounds $T$, encoder $f_\theta$, prediction head $\left(\boldsymbol{w}, b\right)$, hyperparameters $\left(\eta_e, \gamma, \rho, \rho_N, q\right)$}
\Output{Anomaly scores $\hat{\boldsymbol{y}}$}
\tcp{Initialization}
$\boldsymbol{h}^0 \leftarrow f_\theta(\boldsymbol{X})$; $\boldsymbol{c}^0 \leftarrow \boldsymbol{h}^0$; $\boldsymbol{s}^0 \leftarrow \boldsymbol{0}$ \;
$q_{ij}^{\mathrm{init}} \leftarrow \sigma\!\left(2\cos\!\left(\boldsymbol{h}_i^0, \boldsymbol{h}_j^0\right)\right)$ and $r_{ij}^{e, 0} \leftarrow \left(1 - \eta_e\right) + \eta_e q_{ij}^{\mathrm{init}}$ for $\left(v_i, v_j\right) \in E$\;
\tcp{Co-refinement}
\For{$t = 0$ \KwTo $T - 1$}{
    Construct $\boldsymbol{m}_i^t$ and $r_i^{x, t}$ for each node using Eq.~\eqref{eqn:message}\;
    Build the edge-pruned neighborhood $\mathcal{N}_{i, e}^t$ and representation-coordinate mask $\boldsymbol{b}_i^t$ using rate $\rho$\;
    Compute intervention views $\boldsymbol{m}_{i, e}^t$, $\boldsymbol{h}_{i, x}^t$, and $\boldsymbol{m}_{i, x}^t$ by Eq.~\eqref{eqn:intervention-views}\;
    Compute echo risk $\xi_i^t$ by Eqs.~\eqref{eqn:surface-agreement} through~\eqref{eqn:echo-risk}\;
    $g_i^t \leftarrow \mathbf{1}\!\left[\xi_i^t > \alpha_t\right]$\;
    Compute edge compatibility $q_{ij}^t$ by Eq.~\eqref{eqn:edge-score}\;
    Update consensus $\boldsymbol{c}_i^{t + 1}$ and edge credibility $r_{ij}^{e, t + 1}$ using the guarded rules in Eqs.~\eqref{eqn:guarded-consensus} and~\eqref{eqn:guarded-edge}\;
    Compute $\boldsymbol{d}_i^t$, $\boldsymbol{d}_{i, e}^t$, and $\boldsymbol{d}_{i, x}^t$ by Eq.~\eqref{eqn:residual-candidate}\;
    Compute $p_i^t$ and $u_i^t$ by Eqs.~\eqref{eqn:residual-persistence} and~\eqref{eqn:residual-specificity}\;
    Select $\boldsymbol{s}_i^{t + 1} \leftarrow \gamma \pi_i^t\left(\boldsymbol{h}_i^0 - \boldsymbol{c}_i^{t + 1}\right)$ by Eq.~\eqref{eqn:residual-update}\;
}
\tcp{Prediction}
$\boldsymbol{h}_i^T \leftarrow \boldsymbol{c}_i^T + \boldsymbol{s}_i^T$ for all $v_i \in V$\;
$\hat{y}_i \leftarrow \sigma\!\left(\boldsymbol{w}^\top \boldsymbol{h}_i^T + b\right)$ for all $v_i \in V$\;
\KwRet{$\hat{\boldsymbol{y}}$}\;
\end{algorithm}

\subsection{Complexity Analysis}

Let $d$ be the input feature dimension and $D$ the dimension of the encoded node representations. For a two-layer \textsc{MLP} encoder with hidden width $H$, computing $\boldsymbol{h}^0$ costs $O\!\left(NdH + NHD\right)$ time. Initializing edge credibilities in Algorithm~\ref{alg:echosafe} costs $O(\left\lvert E \right\rvert D)$ time.

Each refinement round costs $O(\left\lvert E \right\rvert D)$ for the base and edge-pruned aggregations, edge scoring, and guarded edge updates. The remaining vector operations on node representations cost $O(ND)$. With linear-time order-statistic selection, finding the node-level cutoffs, edge sets, and coordinate masks takes $O\!\left(\left\lvert E \right\rvert + ND\right)$ time per round. For specificity, the $N$ residual norms are computed once in $O(ND)$ time and reused across neighborhoods. Finding the median over each credible-neighbor set then takes $O(\left\lvert E \right\rvert)$ time in total. Thus, the $T$ refinement rounds cost $O\!\left(T\left(\left\lvert E \right\rvert D + ND\right)\right)$ time, and the final prediction step costs $O(ND)$, giving a total forward time of $O\!\left(N\left(dH + HD\right) + T\left(\left\lvert E \right\rvert D + ND\right)\right)$ for $T \ge 1$.

During refinement at inference time, the additional working memory is $O\!\left(\left\lvert E \right\rvert + ND\right)$ when buffers are reused across rounds and edge messages are accumulated directly into node states.

\section{Experimental Settings}
\label{sec:experimental-settings}

Experiments are run on an \textsc{Ubuntu} 18.04 LTS server with four NVIDIA GeForce RTX 3090 GPUs, using \textsc{PyTorch} 2.6.0 and \textsc{CUDA} 12.4. For a fair comparison, all methods use identical corruption instances, random seeds, and optimization budgets. We also use the same hyperparameter settings across methods: a learning rate of \num{0.001}, weight decay of \num{0.0005}, dropout rate of 0.5, early-stopping patience of 20 epochs, and a maximum of 200 training epochs. The hidden size is fixed at 512 across all methods.

\subsection{Default Intervention Settings}
\label{subsec:default-settings}

\textsc{EchoSafe} uses a two-layer \textsc{MLP} encoder with hidden size 512. Unless stated otherwise, we use $T = 4$ refinement rounds, edge-credibility update rate $\eta_e = 0.5$, residual-retention strength $\gamma = 0.5$, shared intervention rate $\rho = 0.2$, and credible-neighbor proportion $\rho_N = 0.5$. All top-fraction thresholds use $q = 0.2$. These defaults are shared across datasets and are not tuned per benchmark.

\subsection{Evaluation Protocol}
\label{subsec:evaluation-protocol}

We split nodes into training, validation, and test sets at a ratio of $4{:}2{:}4$. Unless otherwise stated, each dataset--method combination is run with ten random seeds. We select the checkpoint with the highest validation AUROC and report the mean of the corresponding test score. All reported uncertainty values are \qty{95}{\percent} confidence-interval half-widths computed across runs. For the ten-seed results, each half-width is calculated as $t_{0.975, 9} s / \sqrt{10}$, where $s$ is the sample standard deviation. All methods share the same seeds and corrupted inputs. Statistical differences are assessed at $\alpha = 0.05$. We use two-sided Welch's $t$-tests for all ten-seed tables: \textsc{EchoSafe} is compared with the strongest baseline in method-comparison tables, each variant is compared with the complete model in the ablation table, and each non-default setting is compared with the corresponding default in the corruption-strength table.

\subsection{Independently Generated Joint-Corruption Protocol}
\label{subsec:joint-corruption-protocol}

For structural corruption, we randomly flip \qty{5}{\percent} of the edges: \qty{2.5}{\percent} are generated by deleting existing non-self-loop edges, and \qty{2.5}{\percent} by adding edges that do not exist in the original graph. For feature corruption, we randomly select \qty{10}{\percent} of all nodes and add Gaussian noise to their attributes. For feature dimension $j$, the noise scale is $0.1 \sigma_j$, where $\sigma_j$ is the standard deviation of that dimension.

\subsection{Coupled Joint-Corruption Protocol}
\label{subsec:coupled-corruption-protocol}

We construct the coupled-corruption protocol on all six datasets while keeping the model hyperparameters and random seeds fixed. The corruption budgets remain \qty{5}{\percent} for edges and \qty{10}{\percent} for node features, and every method receives the same corrupted graph for each seed. We randomly choose \qty{10}{\percent} of nodes as jointly corrupted nodes. For each selected node $v_i$, we identify feature-similar normal nodes that are not its observed neighbors, add edges from $v_i$ to selected targets, and delete the same number of its original edges while satisfying the edge budget. We then move its feature vector toward the mean feature of the injected neighbors:
\begin{equation*}
\boldsymbol{x}_i' = 0.5 \boldsymbol{x}_i + 0.5 \boldsymbol{\mu}_i^{\mathrm{tar}},
\end{equation*}
where $\boldsymbol{\mu}_i^{\mathrm{tar}}$ is the mean feature vector of the newly connected targets. Ground-truth normality is used only to generate this controlled corruption and is not provided to any model. The injected edges and modified features therefore create false node--neighborhood agreement rather than two unrelated perturbations.

\subsection{Dataset Statistics}
\label{subsec:dataset-statistics}

Table~\ref{tab:dataset-statistics} summarizes the graph size, feature dimension, and number of anomalies in each benchmark.

\begin{table}[t]
\centering
\caption{Dataset statistics}
\label{tab:dataset-statistics}
\setlength{\tabcolsep}{3.0pt}
\begin{tabular}{lrrrr}
\toprule
Dataset & Nodes & Edges & Features & Anomalies \\
\midrule
\textit{Reddit} & \num{11}\,\textup{K} & \num{168}\,\textup{K} & 64 & 366   \\
\textit{Weibo} & \num{8.4}\,\textup{K} & \num{407}\,\textup{K} & 400 & 868    \\
\textit{Tolokers} & \num{11}\,\textup{K} & \num{519}\,\textup{K} & 10 & \num{2.6}\,\textup{K}  \\
\textit{Elliptic} & \num{203}\,\textup{K} & \num{234}\,\textup{K} & 166 & \num{4.5}\,\textup{K}  \\
\textit{Questions} & \num{48}\,\textup{K} & \num{153}\,\textup{K} & 301 & \num{1.4}\,\textup{K}  \\
\textit{Yelp} & \num{359}\,\textup{K} & \num{1.6}\,\textup{M} & 256 & \num{36}\,\textup{K} \\
\bottomrule
\end{tabular}
\end{table}

\section{Additional Experimental Results}
\label{sec:additional-experiments}

\subsection{Robustness to Corruption Strength}
\label{subsec:corruption-strength}

In Table~\ref{tab:corruption-strength}, we vary the edge and feature corruption ratios from $0.05$ to $0.20$ on six datasets. The feature ratio is fixed at $0.10$ during the edge sweep, while the edge ratio is fixed at $0.05$ during the feature sweep.

\begin{table*}[t]
\centering
\caption{AUROC under different corruption levels}
\label{tab:corruption-strength}
\begin{tabular}{lcccccc}
\toprule
\multirow{2}{*}{Dataset} & \multicolumn{3}{c}{Edge corruption ratio} & \multicolumn{3}{c}{Feature corruption ratio} \\
\cmidrule(lr){2-4}\cmidrule(lr){5-7} & \qty{5}{\percent} & \qty{10}{\percent} & \qty{20}{\percent} & \qty{5}{\percent} & \qty{10}{\percent} & \qty{20}{\percent} \\
\midrule
\textit{Reddit} & $0.660 \pm 0.020$ & $0.666 \pm 0.014$ & $0.661 \pm 0.013$ & $0.659 \pm 0.015$ & $0.660 \pm 0.020$ & $0.660 \pm 0.015$ \\
\textit{Weibo} & $0.970 \pm 0.004$ & $0.968 \pm 0.001$ & $0.965 \pm 0.001$ & $0.968 \pm 0.001$ & $0.970 \pm 0.004$ & $0.969 \pm 0.001$ \\
\textit{Tolokers} & $0.776 \pm 0.002$ & $0.774 \pm 0.001$ & $0.770 \pm 0.001$ & $0.774 \pm 0.004$ & $0.776 \pm 0.002$ & $0.778 \pm 0.002$ \\
\textit{Elliptic} & $0.863 \pm 0.007$ & $0.858 \pm 0.006$ & $0.852 \pm 0.009$ & $0.871 \pm 0.005$ & $0.863 \pm 0.007$ & $0.872 \pm 0.004$ \\
\textit{Questions} & $0.717 \pm 0.002$ & $0.720 \pm 0.004$ & $0.708 \pm 0.003$ & $0.716 \pm 0.004$ & $0.717 \pm 0.002$ & $0.714 \pm 0.004$ \\
\textit{Yelp} & $0.775 \pm 0.002$ & $0.774 \pm 0.001$ & $0.774 \pm 0.001$ & $0.775 \pm 0.001$ & $0.775 \pm 0.002$ & $0.774 \pm 0.001$ \\
\bottomrule
\end{tabular}
\end{table*}

\paragraph{Robustness under edge corruption.}

As edge corruption rises to \qty{20}{\percent}, the macro-average AUROC decreases from $0.794$ to $0.788$. Significant reductions appear mainly at this most severe setting, while \textit{Reddit} remains stable and no dataset exhibits a collapse. This suggests that edge interventions continue to isolate unreliable neighborhoods as structural noise accumulates.

\paragraph{Robustness under feature corruption.}

Across the feature sweep, the macro-average AUROC remains close across settings, at $0.794$, $0.794$, and $0.795$ for \qty{5}{\percent}, \qty{10}{\percent}, and \qty{20}{\percent} feature corruption, respectively.

\paragraph{Overall robustness.}

Overall, \textsc{EchoSafe} remains competitive across the tested corruption intensities, and degradation under stronger edge corruption is gradual rather than abrupt.

\paragraph{Comparison across corruption strengths.}

Table~\ref{tab:corruption-strength-baselines} compares all methods on identical inputs under independently generated joint corruption. Gaussian noise is applied to \qty{10}{\percent} of nodes in every setting. The edge-flip experiments use the default noise scale of $0.1 \sigma_j$, and the feature-noise experiments use the default edge-flip rate of \qty{5}{\percent}.

\begin{table}[t]
\centering
\caption{Mean AUROC across six datasets. First place counts datasets where \textsc{EchoSafe} ranks first}
\label{tab:corruption-strength-baselines}
\setlength{\tabcolsep}{2.8pt}
\begin{tabular}{@{}lccc@{}}
\toprule
Corruption setting & \textsc{EchoSafe} & Best baseline & First place \\
\midrule
\qty{1}{\percent} edge flips & 0.789 & 0.783 & 3/6 \\
\qty{2.5}{\percent} edge flips & 0.798 & 0.779 & 5/6 \\
\qty{10}{\percent} edge flips & 0.794 & 0.775 & 5/6 \\
\qty{20}{\percent} edge flips & 0.788 & 0.774 & 6/6 \\
Feature noise ($0.5 \sigma_j$) & 0.796 & 0.779 & 5/6 \\
Feature noise ($1.0 \sigma_j$) & 0.794 & 0.778 & 5/6 \\
\bottomrule
\end{tabular}
\end{table}

At the lowest edge-flip rate of \qty{1}{\percent}, \textsc{EchoSafe} leads the strongest baseline by $0.006$ in mean AUROC. This lead peaks at $0.019$ at both \qty{2.5}{\percent} and \qty{10}{\percent} and is $0.014$ at \qty{20}{\percent}, where \textsc{EchoSafe} ranks first on all six datasets. At five and ten times the default feature-noise scale, \textsc{EchoSafe} ranks first on five datasets in each setting, with mean AUROC leads of $0.017$ and $0.016$, respectively.

\subsection{Surrogate-Based Joint Perturbations}
\label{subsec:surrogate-perturbations}

We train a \textsc{GCN} surrogate using only the labels in the training split. We use \textsc{PRBCD} to perturb the edges with a budget of $0.05 \left\lvert E \right\rvert$ and projected gradient descent (\textsc{PGD}) to perturb the features of \qty{10}{\percent} of nodes. Each change in feature dimension $j$ is bounded in magnitude by $0.1 \sigma_j$. We train every method on the same perturbed graph.

\begin{table}[t]
\centering
\caption{AUROC under joint edge and feature perturbations generated using a \textsc{GCN} surrogate. The best baseline is selected separately for each dataset}
\label{tab:surrogate-perturbations}
\begin{tabular}{lcc}
\toprule
Dataset & Best baseline & \textsc{EchoSafe} \\
\midrule
\textit{Reddit} & 0.658 & \textbf{0.663} \\
\textit{Weibo} & 0.947 & \textbf{0.977} \\
\textit{Tolokers} & 0.698 & \textbf{0.806} \\
\textit{Elliptic} & 0.787 & \textbf{0.860} \\
\textit{Questions} & 0.620 & \textbf{0.673} \\
\textit{Yelp} & 0.839 & \textbf{0.877} \\
\bottomrule
\end{tabular}
\end{table}

\textsc{EchoSafe} leads the best baseline on all six datasets in Table~\ref{tab:surrogate-perturbations}, with a mean AUROC gain of $0.051$. The advantage varies across datasets, from $0.005$ on \textit{Reddit} to $0.108$ on \textit{Tolokers}.

\subsection{Additional Metrics under Joint Corruption}
\label{subsec:additional-metrics}

Table~\ref{tab:joint-additional} shows that \textsc{EchoSafe} leads macro-F1 on three datasets and PR-AUC on five, with its clearest gains on \textit{Questions} and \textit{Yelp}. However, weaker macro-F1 on \textit{Reddit} and \textit{Tolokers} and weaker PR-AUC on \textit{Elliptic} show that robust overall ranking does not guarantee equally strong threshold calibration or minority-focused ranking on every dataset.

\begin{table*}[t]
\centering
\caption{Macro-F1 and PR-AUC under joint structure--feature corruption}
\label{tab:joint-additional}
\setlength{\tabcolsep}{3.0pt}
\begin{tabular}{lccccccc}
\toprule
Dataset & \textsc{BWGNN} & \textsc{CARE-GNN} & \textsc{Pro-GNN} & \textsc{UGD} & \textsc{JDR} & \textsc{CES2-GAD} & \textsc{EchoSafe} \\
\midrule
\multicolumn{8}{l}{\textit{Macro-F1}} \\
\textit{Reddit} & \textbf{0.522 $\pm$ 0.001} & \underline{0.520 $\pm$ 0.002} & $0.516 \pm 0.011$ & $0.517 \pm 0.006$ & $0.517 \pm 0.006$ & $0.517 \pm 0.004$ & $0.516 \pm 0.005$ \\
\textit{Weibo} & $0.876 \pm 0.008$ & $0.865 \pm 0.004$ & \textbf{0.890 $\pm$ 0.011} & $0.858 \pm 0.008$ & $0.884 \pm 0.004$ & $0.873 \pm 0.005$ & \underline{0.890 $\pm$ 0.004} \\
\textit{Tolokers} & \textbf{0.644 $\pm$ 0.001} & $0.633 \pm 0.003$ & $0.603 \pm 0.003$ & $0.598 \pm 0.002$ & $0.605 \pm 0.009$ & $0.639 \pm 0.001$ & \underline{0.640 $\pm$ 0.003} \\
\textit{Elliptic} & $0.659 \pm 0.034$ & \underline{0.685 $\pm$ 0.005} & $0.648 \pm 0.009$ & $0.653 \pm 0.008$ & $0.647 \pm 0.006$ & $0.678 \pm 0.008$ & \textbf{0.696 $\pm$ 0.006} \\
\textit{Questions} & $0.558 \pm 0.021$ & \underline{0.581 $\pm$ 0.005} & $0.558 \pm 0.008$ & $0.556 \pm 0.006$ & $0.563 \pm 0.003$ & $0.570 \pm 0.002$ & \textbf{0.600 $\pm$ 0.004} \\
\textit{Yelp} & $0.585 \pm 0.013$ & $0.605 \pm 0.001$ & $0.605 \pm 0.001$ & \underline{0.609 $\pm$ 0.001} & $0.602 \pm 0.001$ & $0.608 \pm 0.001$ & \textbf{0.610 $\pm$ 0.001} \\
\midrule
\multicolumn{8}{l}{\textit{PR-AUC}} \\
\textit{Reddit} & $0.045 \pm 0.000$ & \underline{0.061 $\pm$ 0.001} & $0.050 \pm 0.008$ & $0.055 \pm 0.001$ & $0.055 \pm 0.001$ & $0.051 \pm 0.003$ & \textbf{0.063 $\pm$ 0.005} \\
\textit{Weibo} & $0.825 \pm 0.009$ & $0.834 \pm 0.007$ & \underline{0.872 $\pm$ 0.029} & $0.808 \pm 0.015$ & $0.871 \pm 0.004$ & $0.845 \pm 0.012$ & \textbf{0.874 $\pm$ 0.014} \\
\textit{Tolokers} & $0.449 \pm 0.002$ & $0.405 \pm 0.003$ & $0.352 \pm 0.001$ & $0.353 \pm 0.001$ & $0.356 \pm 0.016$ & \underline{0.450 $\pm$ 0.002} & \textbf{0.451 $\pm$ 0.001} \\
\textit{Elliptic} & \underline{0.292 $\pm$ 0.054} & $0.289 \pm 0.004$ & $0.275 \pm 0.021$ & $0.279 \pm 0.010$ & $0.259 \pm 0.012$ & \textbf{0.326 $\pm$ 0.011} & $0.274 \pm 0.011$ \\
\textit{Questions} & $0.091 \pm 0.031$ & \underline{0.132 $\pm$ 0.006} & $0.099 \pm 0.010$ & $0.097 \pm 0.011$ & $0.111 \pm 0.004$ & $0.124 \pm 0.003$ & \textbf{0.171 $\pm$ 0.001} \\
\textit{Yelp} & $0.213 \pm 0.021$ & $0.241 \pm 0.001$ & $0.242 \pm 0.001$ & \underline{0.246 $\pm$ 0.001} & $0.237 \pm 0.001$ & $0.245 \pm 0.001$ & \textbf{0.249 $\pm$ 0.001} \\
\bottomrule
\end{tabular}
\end{table*}

\subsection{Performance on Clean Graphs}

We additionally evaluate all methods on the original versions of all six benchmarks, without injecting structural or feature corruption. This sanity check asks whether \textsc{EchoSafe}'s safeguards suppress useful anomaly evidence when the input graph is already clean. Table~\ref{tab:clean-main} reports AUROC under the same evaluation protocol as the main experiment.

\begin{table*}[t]
\centering
\caption{AUROC results on clean graphs}
\label{tab:clean-main}
\setlength{\tabcolsep}{2.8pt}
\begin{tabular}{lccccccc}
\toprule
Method & \textit{Reddit} & \textit{Weibo} & \textit{Tolokers} & \textit{Elliptic} & \textit{Questions} & \textit{Yelp} & Average \\
\midrule
\textsc{BWGNN} & $0.578 \pm 0.001$ & $0.930 \pm 0.007$ & $0.778 \pm 0.001$ & $0.831 \pm 0.056$ & $0.673 \pm 0.019$ & $0.7369 \pm 0.0272$ & $0.754$ \\
\textsc{CARE-GNN} & \textbf{0.657 $\pm$ 0.004} & $0.946 \pm 0.011$ & $0.764 \pm 0.001$ & \underline{0.868 $\pm$ 0.001} & $0.687 \pm 0.001$ & $0.7706 \pm 0.0009$ & $0.782$ \\
\textsc{Pro-GNN} & $0.605 \pm 0.057$ & \textbf{0.986 $\pm$ 0.003} & $0.720 \pm 0.001$ & $0.836 \pm 0.006$ & $0.674 \pm 0.007$ & $0.7547 \pm 0.0009$ & $0.763$ \\
\textsc{UGD} & $0.642 \pm 0.004$ & \underline{0.982 $\pm$ 0.001} & $0.725 \pm 0.001$ & $0.850 \pm 0.003$ & $0.686 \pm 0.001$ & $0.7751 \pm 0.0011$ & $0.777$ \\
\textsc{JDR} & \underline{0.646 $\pm$ 0.009} & $0.968 \pm 0.004$ & $0.729 \pm 0.016$ & $0.844 \pm 0.003$ & $0.690 \pm 0.001$ & $0.7661 \pm 0.0009$ & $0.774$ \\
\textsc{CES2-GAD} & $0.610 \pm 0.011$ & $0.965 \pm 0.009$ & \underline{0.779 $\pm$ 0.001} & \textbf{0.871 $\pm$ 0.003} & \underline{0.704 $\pm$ 0.001} & \underline{0.7792 $\pm$ 0.0001} & \underline{0.785} \\
\textsc{EchoSafe} & $0.629 \pm 0.049$ & $0.970 \pm 0.003$ & \textbf{0.789 $\pm$ 0.001} & $0.865 \pm 0.005$ & \textbf{0.716 $\pm$ 0.002} & \textbf{0.7835 $\pm$ 0.0016} & \textbf{0.792} \\
\bottomrule
\end{tabular}
\end{table*}

On clean graphs, \textsc{EchoSafe} remains strongest on \textit{Tolokers}, \textit{Questions}, and \textit{Yelp} and achieves the best average AUROC ($0.792$ versus $0.785$ for the strongest baseline). The weaker results on \textit{Reddit}, \textit{Weibo}, and \textit{Elliptic} show that the safeguards impose no uniform penalty, yet other inductive biases can remain preferable when both views are already reliable.

\section{Proofs for Mechanism Guarantees}
\label{sec:proofs}

\subsection{Exact Gate Boundary and Robust No-Freeze Certificate}

\begin{theorem}[Exact gate boundary and robust no-freeze certificate]
\label{thm:false-freeze}
For $\alpha_t \ge 0$, $a_i^t \le 0$ implies $g_i^t = 0$; otherwise,
\begin{equation}
\label{eqn:exact-gate-boundary}
\begin{aligned}
g_i^t = 1
&\iff z_i^t > \frac{\alpha_t}{a_i^t}\\
&\iff \left\lvert a_i^t - a_{i, e}^t\right\rvert + \left\lvert a_i^t - a_{i, x}^t\right\rvert
> \frac{2 \alpha_t}{a_i^t}.
\end{aligned}
\end{equation}
If $\xi_i^t \le \alpha_t - \kappa$ for $\kappa > 0$, the node also remains ungated after perturbation whenever
\begin{equation*}
3 \epsilon_a + \frac{1}{2} \left(\epsilon_e + \epsilon_x\right) + \epsilon_\alpha \le \kappa.
\end{equation*}
Here $\epsilon_a$, $\epsilon_e$, $\epsilon_x$, and $\epsilon_\alpha$ bound the changes in $a_i^t$, $a_{i, e}^t$, $a_{i, x}^t$, and $\alpha_t$, respectively.
\end{theorem}
\begin{proof}
Cosine similarity lies in $\left[-1, 1\right]$, so Eq.~\eqref{eqn:intervention-instability} gives $z_i^t \in \left[0, 2\right]$. If $a_i^t \le 0$, then $\left[a_i^t\right]_+ = 0$ and the strict test in Eq.~\eqref{eqn:echo-gate} does not fire. For $a_i^t > 0$, dividing $a_i^t z_i^t > \alpha_t$ by $a_i^t$ and substituting Eq.~\eqref{eqn:intervention-instability} proves Eq.~\eqref{eqn:exact-gate-boundary}.

For the robustness statement, write primed quantities for the perturbed measurements. Since $z_i^{t\prime} \in \left[0, 2\right]$, $\left\lvert a_i^t \right\rvert \le 1$, and
\begin{equation*}
\left\lvert z_i^{t\prime} - z_i^t\right\rvert
\le \epsilon_a + \frac{1}{2} \left(\epsilon_e + \epsilon_x\right),
\end{equation*}
we have
\begin{equation*}
\begin{aligned}
\left\lvert \left[a_i^{t\prime}\right]_+ z_i^{t\prime} - \left[a_i^t\right]_+ z_i^t\right\rvert
&\le \left\lvert \left[a_i^{t\prime}\right]_+ - \left[a_i^t\right]_+\right\rvert\,\left\lvert z_i^{t\prime}\right\rvert\\
&\quad + \left[a_i^t\right]_+\left\lvert z_i^{t\prime} - z_i^t\right\rvert\\
&\le 3 \epsilon_a + \frac{1}{2} \left(\epsilon_e + \epsilon_x\right).
\end{aligned}
\end{equation*}
Let $\left\lvert \alpha_t' - \alpha_t \right\rvert \le \epsilon_\alpha$. Under the stated margin condition,
\begin{equation*}
\xi_i^{t\prime}
\le \alpha_t - \kappa + 3 \epsilon_a + \frac{1}{2} \left(\epsilon_e + \epsilon_x\right)
\le \alpha_t - \epsilon_\alpha \le \alpha_t',
\end{equation*}
so the strict gate again remains off.
\end{proof}

\subsection{Cumulative Anti-Echo Descent}

\begin{proposition}[Cumulative anti-echo descent]
\label{thm:monotonicity}
If at least one endpoint of $\left(v_i, v_j\right)$ is gated in every round $\tau = t, \dots, t + K - 1$, then
\begin{equation*}
\begin{aligned}
r_{ij}^{e, t + K}
&= r_{ij}^{e, t} - \eta_e \sum_{\tau = t}^{t + K - 1}
\left[r_{ij}^{e, \tau} - q_{ij}^{\tau}\right]_+\\
&\le r_{ij}^{e, t}.
\end{aligned}
\end{equation*}
If $v_i$ is gated throughout, then $\boldsymbol{c}_i^{t + K} = \boldsymbol{c}_i^t$ and $R_i^t = \sum_{j \in \mathcal{N}_i} r_{ij}^{e, t}$ is non-increasing.
\end{proposition}
\begin{proof}
When either endpoint is gated, the first branch of Eq.~\eqref{eqn:guarded-edge} gives
\begin{equation*}
r_{ij}^{e, \tau + 1} = r_{ij}^{e, \tau}
- \eta_e \left[r_{ij}^{e, \tau} - q_{ij}^{\tau}\right]_+.
\end{equation*}
Applying this identity in each of the $K$ rounds and telescoping proves the cumulative formula and monotonicity. If $g_i^\tau = 1$ throughout the interval, Eq.~\eqref{eqn:guarded-consensus} gives $\boldsymbol{c}_i^{\tau + 1} = \boldsymbol{c}_i^\tau$ in every round, hence $\boldsymbol{c}_i^{t + K} = \boldsymbol{c}_i^t$. Every incident edge also satisfies the descent identity; summing over $j \in \mathcal{N}_i$ proves $R_i^{t + K} \le R_i^t$.
\end{proof}

\subsection{Finite-Sample Residual Separation}

\begin{theorem}[Finite-sample residual separation]
\label{thm:residual-separation}
Condition on the round-$t$ thresholds $(\beta_t, \delta_t)$ with $\delta_t > 0$, and assume $u_i^t > 0$. For each class $Y \in \{A, C\}$ (anomaly evidence $A$ or corruption residuals $C$), suppose that conditionally on $(\beta_t, \delta_t)$ and class $Y$, persistence $p_i^t$ is sub-Gaussian with mean $\mu_p^Y$ and variance proxy $(\sigma_p^Y)^2$ ($\sigma_p^Y > 0$), and log-specificity $\log u_i^t$ is sub-Gaussian with mean $\mu_u^Y$ and variance proxy $(\sigma_u^Y)^2$ ($\sigma_u^Y > 0$). All probabilities below are conditional on $(\beta_t, \delta_t)$.

\textbf{Rejecting anomaly evidence.} If both class-$A$ means exceed their thresholds, i.e., $\Delta_p^A = \mu_p^A - \beta_t > 0$ and $\Delta_u^A = \mu_u^A - \log \delta_t > 0$, then
\begin{equation}
\label{eqn:anomaly-rejection-bound}
\begin{aligned}
\Pr\!\left(\pi_i^t = 0 \mid A\right)
&\le \exp\!\left[-\left(\Delta_p^A / \sigma_p^A\right)^2 / 2\right]\\
&\quad + \exp\!\left[-\left(\Delta_u^A / \sigma_u^A\right)^2 / 2\right].
\end{aligned}
\end{equation}

\begin{samepage}
\textbf{Accepting corruption residuals.} Define $\Delta_p^C = \beta_t - \mu_p^C$ and $\Delta_u^C = \log \delta_t - \mu_u^C$. Then
\begin{equation}
\label{eqn:corruption-acceptance-bound}
\begin{aligned}
\Pr\!\left(\pi_i^t = 1 \mid C\right)
&\le \exp\!\left[-\left(\Delta_p^C / \sigma_p^C\right)^2 / 2\right]
\quad \text{if } \Delta_p^C > 0,\\
\Pr\!\left(\pi_i^t = 1 \mid C\right)
&\le \exp\!\left[-\left(\Delta_u^C / \sigma_u^C\right)^2 / 2\right]
\quad \text{if } \Delta_u^C > 0,
\end{aligned}
\end{equation}
\end{samepage}
and when both gaps are positive, the minimum of the two bounds holds. 
\end{theorem}
\begin{proof}
Since $\log(\cdot)$ is strictly increasing, Eq.~\eqref{eqn:residual-update} implies that anomaly evidence is rejected if and only if $p_i^t \le \beta_t$ or $\log u_i^t \le \log \delta_t$, i.e., $p_i^t - \mu_p^A \le -\Delta_p^A$ or $\log u_i^t - \mu_u^A \le -\Delta_u^A$. Applying the sub-Gaussian lower-tail bound to each event and combining them via a union bound yields Eq.~\eqref{eqn:anomaly-rejection-bound}.

Conversely, acceptance ($\pi_i^t = 1$) requires passing both thresholds, $p_i^t > \beta_t$ and $\log u_i^t > \log \delta_t$, so
\begin{equation*}
\begin{aligned}
\Pr\!\left(\pi_i^t = 1 \mid C\right)
&\le \min\bigl\{\Pr\!\left(p_i^t > \beta_t \mid C\right),\\
&\qquad\quad \Pr\!\left(\log u_i^t > \log \delta_t \mid C\right)\bigr\}.
\end{aligned}
\end{equation*}
When $\Delta_p^C > 0$, the event $p_i^t > \beta_t$ is equivalent to $p_i^t - \mu_p^C > \Delta_p^C$, and the sub-Gaussian upper-tail bound yields the first inequality in Eq.~\eqref{eqn:corruption-acceptance-bound}; the same argument for $\log u_i^t$ when $\Delta_u^C > 0$ yields the second, and taking the minimum gives the tighter bound whenever both gaps are positive. (If, in addition, $p_i^t$ and $u_i^t$ are conditionally independent given class $C$ and $(\beta_t, \delta_t)$, the product of the two bounds also holds.)

\end{proof}

\section{Limitations}

\textsc{EchoSafe} is designed for joint structure--feature corruption, not for every anomaly regime. Large collective anomalies may fall outside the gate's reliable operating regime if the interventions suppress their supporting evidence in the same way that they suppress camouflage. The analysis is local and conditional: it characterizes when the mechanism preserves anomaly evidence, but it does not prove global stability for the full coupled dynamics. The residual selector favors stable, node-specific residuals, so diffuse anomalies or anomalies that resemble widespread feature corruption may be over-shrunk. The intervention tests also add computation, and deployment on very large graphs may need candidate-edge engineering beyond the core method.

\end{document}